\documentclass[letterpaper]{article}
\usepackage{aaai2027}
\nocopyright
\usepackage[hyphens]{url}
\usepackage{graphicx}
\usepackage{natbib}
\usepackage{caption}
\usepackage{booktabs}
\usepackage{amsmath,amssymb}
\title{Model and Harness: Execution Repairs\\and Policy Adaptation in Pac-Man}
\author{Edward Wang\textsuperscript{1}, Xinglu Wang, Zhenan Fan\textsuperscript{2}, Yong Zhang\textsuperscript{2}}
\affiliations{}

\begin{document}
\maketitle
\begingroup
\makeatletter
\renewcommand{\@makefntext}[1]{\noindent#1}
\makeatother
\renewcommand{\thefootnote}{}
\footnotetext[0]{\fontsize{9}{12}\selectfont\raggedright
\mbox{\textsuperscript{1}\,University of British Columbia, Canada}\enspace\allowbreak
\mbox{\textsuperscript{2}\,Huawei Technologies Canada, BC, Canada}\par}
\endgroup

\begin{abstract}
When an agent's policy and execution harness both change, how can researchers tell which change improved its behavior? We study this question in a 13-level Pac-Man game where the policy chooses objectives and the harness plans and executes moves. We used threat profiling to estimate how often play from a saved board failed within 20 moves. To train the later checkpoint on difficult states with an immediate policy choice, we applied choice-aware filtering, retaining states that offered at least two candidate objectives. To diagnose harness failures, we used counterfactual replay to test alternative movement sequences from earlier saved positions. In 17 of 24 lost games, replay confirmed that a move rejected by the harness began a route that kept Pac-Man alive for ten moves. Separate traces showed Pac-Man circling safely while pellets remained, motivating a stall-recovery repair. We evaluated an early and a later checkpoint from one training lineage on the same 25 development seeds. The repair raised full-game clears from 16 to 23 at both checkpoints. With either harness held fixed, the later checkpoint earned more points at the same clear count. Under the repaired harness, ghost captures accounted for 83.5\% of its mean score advantage. These findings motivate model--harness co-evolution guided by failure analysis. Future work could equip a master agent with both harness-editing and RL-training tools, allowing it to diagnose failures, choose and evaluate an intervention, and use the resulting behavior to guide subsequent rounds of recursive self-improvement.
\end{abstract}

\section{Introduction}
A Pac-Man agent can die at a junction because its policy chose a poor objective or because its execution harness ruled out a viable escape. It can also stay alive for thousands of moves while circling a chamber with pellets left to collect. These failures call for different interventions. Training can change which objective the policy selects. Repairing the harness can change which routes are available to every policy that uses it. In our 13-level Pac-Man game, we ask what each intervention contributed and how gameplay evidence can distinguish the two.

To decide where to train the policy, we started from a practical difficulty: by the time Pac-Man loses a life, the opportunity to escape may already have passed. We therefore saved boards leading up to failures and measured how difficult it was for the current agent to continue from them. Our threat profile estimates, for each board, the fraction of 32 sampled continuations that fail within 20 moves, counting an earlier live level completion as a success. As training progressed, we revisited earlier boards to see which remained difficult and collected fresh boards to find difficulties the updated policy actually encountered. Difficulty alone leaves open whether the policy has a choice at the restored state. For the later checkpoint's training, we applied choice-aware filtering, retaining hard states that offered at least two initial objectives. This selected 315 of the 1,190 hard states and ensured that each training continuation began with a choice among objectives.

We used counterfactual replay to restore a saved simulator state and test an alternative movement sequence, asking whether a route excluded by the harness could keep Pac-Man alive. Across 24 games that ended in game over, replaying the final decision revealed no legal move that avoided the immediate loss. Looking earlier changed the diagnosis. In 17 games, the harness had blocked the first move of a route that survived ten moves in replay. At one junction, the harness allowed only a downward move. Taking the rejected upward move let Pac-Man step aside, wait for a ghost to pass, and return to the junction safely. This evidence guided the motion-guard repair. Later games exposed a separate problem: the harness kept Pac-Man moving safely around a chamber without collecting the remaining pellets. Those traces motivated the stall-recovery repair.

Because checkpoint gameplay guided harness development, comparing only the early agent with the final agent would combine changes to policy weights and execution rules. We therefore tested an early and a later checkpoint both before and after adding stall recovery, using the same 25 development seeds for all four combinations. Holding the checkpoint fixed showed what the repair changed. Holding the harness fixed showed how the checkpoints differed. We tracked both completion and the sources of game score because collecting the remaining pellets finishes a level, while pursuing edible ghosts can earn substantial points within it.

\begin{figure*}[t]
\centering
\includegraphics[width=\textwidth]{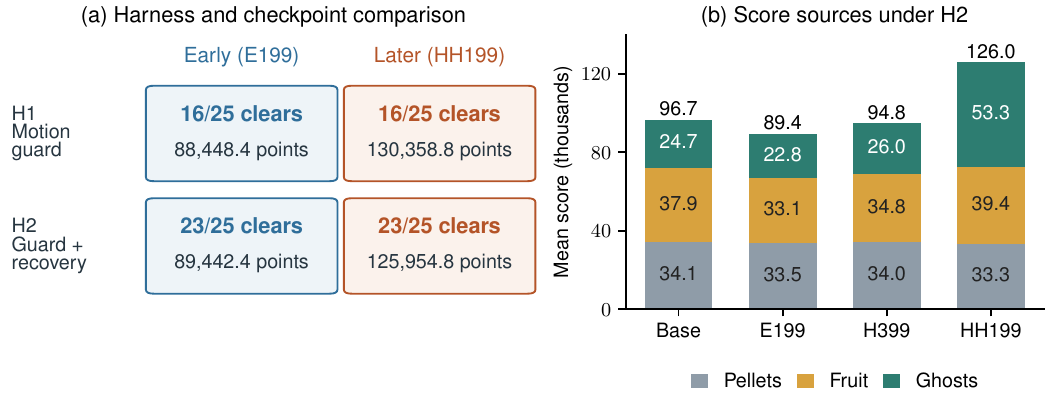}
\caption{Two comparisons on the same 25 development seeds. (a) Columns hold the checkpoint fixed: stall recovery raises full clears from 16/25 to 23/25 at both. Rows hold the harness fixed: the later checkpoint earns more points with the same total clear count. (b) Under the repaired harness (H2), ghost points explain 83.5\% of the early-to-later mean score gap. Means include caps and game overs; Table~\ref{tab:results} retains all eight configurations.}
\label{fig:results}
\end{figure*}

The comparisons reveal a division of labor in this agent (Figure~\ref{fig:results}). Adding stall recovery raised full-game clears from 16/25 to 23/25 at both checkpoints. With either harness fixed, the later checkpoint earned more points at the same total clear count. Under the repaired harness, ghost captures accounted for 83.5\% of its mean score advantage. That difference was already visible over the first six levels, which both checkpoints completed on every seed: the later checkpoint earned more ghost points on all 25 paired seeds. The harness repair helped Pac-Man finish games that had stalled, while the checkpoint comparison revealed a consistent difference in how it scored during play.

\section{Agent Interface and Study Design}
\label{sec:study}
\begin{figure*}[t]
\centering
\includegraphics[width=\textwidth]{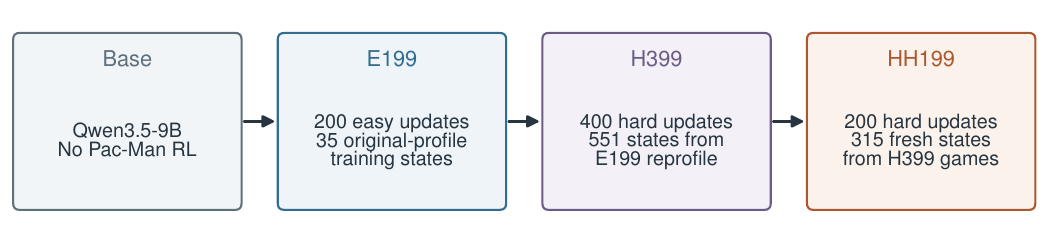}
\caption{Ancestry of the compared checkpoints. The early checkpoint (E199) learns from the original easy-state bank; the direct parent (H399) learns from the same reference bank after reprofiling; the later checkpoint (HH199) learns from fresh parent-checkpoint games. Counts are updates through the evaluated weights. The last stage continued through update 599.}
\label{fig:lineage}
\end{figure*}

\subsection{The Agent, Task Goal, and Training Reward}
We adapted David Reilly's \emph{pacman-python} \citep{reillypacmanpython}. Given a rendered board and candidate objectives, the model chooses \textsc{Collect}, \textsc{Avoid}, or \textsc{Eliminate}. The harness offers these objectives, plans primitive moves, remembers recent progress, and can override a move in an emergency. It has access to simulator map geometry and ghost motion state. People manually revised this harness after inspecting checkpoint rollouts; RL updated the model weights.

The instruction asks the agent to clear as many levels as possible by collecting every ordinary pellet. A full clear completes all 13 playable levels. Training instead rewards surviving a short continuation, including completing the current level alive earlier. Game score also rewards fruit and ghost captures. We examined score after reviewing the development runs; level completion remained the stated task goal.

\subsection{Checkpoints and Training Lineage}
\label{sec:methodology}
\label{sec:threat}
The lineage starts from the released, post-trained Qwen3.5-9B model, called Base \citep{qwen35}. The early checkpoint (E199) follows 200 RL updates on easy states. Further training on reprofiled hard states produces H399, the direct parent of the later checkpoint (HH199). The later checkpoint contains 200 additional updates on hard states collected from new parent-checkpoint games (Figure~\ref{fig:lineage}).

Training states were selected by estimated \emph{threat}: the fraction of 32 sampled continuations that failed within 20 moves, allowing earlier live level completion. Hard states had high observed continuation-failure rates. Reprofiling asked how difficult the same saved states were for the updated policy; fresh collection asked which difficulties the updated agent now encountered. When constructing the final-stage training set, we applied \emph{choice-aware filtering}: retain hard states with at least two candidate objectives at the initial decision. This selected 315 states so each training continuation began with an immediate policy choice. Appendix~\ref{sec:profile-formal} gives the estimator, worked example, and band thresholds.

RL used GRPO \citep{shao2024deepseekmath} with binary continuation-survival reward and no score or pellet shaping. Each stage fixed its harness and training set. Figure~\ref{fig:training-reward} shows higher mean reward over the last 20 than the first 20 updates of each evaluated segment. Its cutoffs identify the weights used here.

Before we collected the final-stage training states, H399 games exposed problems with ghost pathfinding and with collecting the last pellets. Later, HH199 games revealed that the harness could abandon a portal route or block a viable escape, prompting the H0 and H1 repairs, respectively. Games from both E199 and HH199 then exposed the chamber stalls that motivated the final recovery repair (H2). Appendix~\ref{sec:profile-details} retains the full training history.

\subsection{Paired Games and Recorded Evidence}
\label{sec:crossed}
The main comparison evaluates the early and later checkpoints under two harness versions: H1 with the motion guard and H2 with added stall recovery. We evaluated the later checkpoint while its training run was still in progress and retained the weights at update 199 for the harness comparison. Training subsequently continued through update 599.

We used the same 25 seeds (0--24) for every configuration. Gameplay traces from these seeds guided the harness repairs, and rerunning the seeds let us track which previously stalled games went on to clear. Each level had a 10,000-move limit. We retain capped and game-over runs in every aggregate. Both harness versions use the same engine, serving layout, and game settings. Additional comparisons use the earlier portal-recovery harness (H0), the direct parent, and the original model: eight configurations and 200 completed games in total (Table~\ref{tab:results}). H0/H1/H2 name evaluation harness versions, not one harness per training stage. There is one training lineage and no independent training repetitions.

For saved-board diagnosis, we compare legal moves with those retained by the action filter and replay alternatives. Full-game traces record the selected objective, later overrides, and the routine that issued each move. They omit the complete set of objectives offered at each decision. We reconstruct points from pellet, fruit, and ghost transitions; Appendix~\ref{sec:behavior} gives the accounting and decision counts.

\section{Harness Repair Restores Pellet Progress}
\label{sec:harness}
Pac-Man kept circling a chamber on level 13 while pellets remained. The loops covered 11--21 tiles, wider than the harness's small-cycle detector recognized. Emergency logic issued 137,196 of the 137,197 moves in the final stagnant segments. Seven early-checkpoint games and eight later-checkpoint games reached the move limit this way. Repairing this behavior raised full-game clears from 16/25 to 23/25 at both fixed checkpoints.

\subsection{Recognizing and Escaping the Stall}
\label{sec:progress-recovery}
Ghosts could not enter the chamber, but Pac-Man could leave through player-only portals. The old harness preserved survival while repeatedly missing the remaining pellets or an exit. The repair checks the connected region after 64 moves without ordinary-pellet progress. It collects local pellets and prefers a portal exit verified against current ghost motion.

If no verified exit exists after 128 stagnant moves, the harness permits one uncertain crossing with a spare life, at most once for an unchanged ordinary-pellet layout. It spends that allowance only when the crossing executes and remembers the expenditure after respawn. The motion guard remains active. This allows a limited risk to make progress instead of circling indefinitely.

We replayed two saved snapshots from each stalled game. All 30 reached a local escape in 1--159 moves: 14 without losing a life and 16 with one life lost. None ended in game over. We then evaluated full games from the same 25 seeds at each checkpoint.

\subsection{Full-Game Gains and Regressions}
\label{sec:shared-gains}
All 15 formerly capped checkpoint--seed cases cleared under the repaired harness. In 13, the recovery routine issued at least one move on level 13, where the earlier game had stalled: all seven early-checkpoint cases and six of the eight later-checkpoint cases. The other two, later-checkpoint seeds 10 and 14, cleared without a recorded recovery move. These records place the routine in most improved runs, but do not establish that an uncertain crossing was necessary.

The early checkpoint gained seven clears. The later checkpoint gained eight cap-to-clear changes and one game-over-to-clear change (seed 22), while two former clears became game overs (seeds 7 and 24). Both regressions ended on level 9, and neither trace records a move issued by the new recovery routine. Their cause remains unresolved. The net gain is seven clears at each checkpoint, but the later checkpoint's mean score fell from 130,358.8 to 125,954.8. More completed games did not yield more points. Appendix~\ref{sec:behavior} retains the regression timing and action records.

\begin{figure}[t]
\centering
\includegraphics[width=\columnwidth]{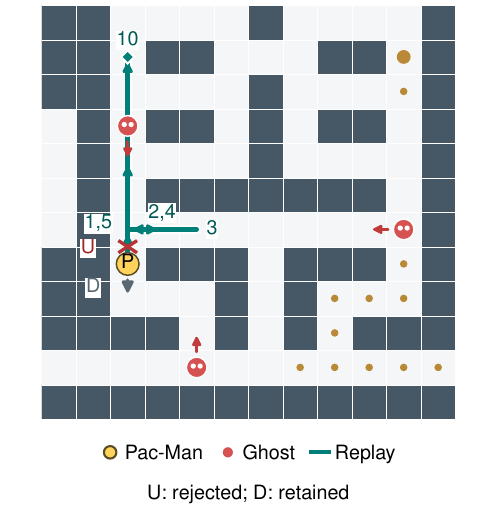}
\caption{The earlier filter blocks a viable escape (later checkpoint, H0, seed 0, level 6, after move 2,762). It allows only down (D), whose recorded branch dies four moves later. Counterfactual replay beginning with the rejected up move (U) survives ten moves. Pac-Man steps right, lets the ghost pass, and returns to the junction on move five before heading up. Red arrows show initial ghost motion; teal arrows and numbers trace the replay. This case motivated the motion guard, before the stall-recovery repair.}
\label{fig:escape-replay}
\end{figure}

\subsection{Earlier Repair: Reaching the Portal}
\label{sec:repair-history}
The stall repair followed two earlier harness changes, also informed by games from the later checkpoint. In one level-13 game on seed 7, the harness planned a route to a portal, then replanned before Pac-Man reached it. Four saved snapshots from this game had no candidate objectives. Changing the model's selection could not fix those immediate actions because there was no offered choice.

The portal repair (H0) retained the escape route and rechecked each next move. In four snapshots from that game, retaining the route let Pac-Man cross the portal alive and restored the model's ability to choose an objective within 32 moves.

\subsection{Earlier Repair: Allowing a Viable Escape}
\label{sec:motion-guard}
At another junction, Pac-Man could move up or down, but the harness allowed only down. The recorded branch died four moves later. From the same saved board, a counterfactual replay beginning with the rejected up move survived ten moves: Pac-Man stepped aside into a corridor, let an approaching ghost pass, then returned to the junction. Figure~\ref{fig:escape-replay} shows this earlier motion-filter failure, which motivated the motion guard used in the main comparison.

The broader counterfactual replay audit examined 24 lost games from the later checkpoint under the portal-recovery harness. We searched 287 earlier states and found candidate escape routes in 20 games. Counterfactual replay confirmed ten moves of local survival in each; in 17 games, the filter had blocked the route's first move. Replaying only the final decision had found no one-step escape in any of the 24 games. Looking earlier revealed the opportunity the harness had missed.

The motion guard (H1) checks all legal first directions for a ten-move route that avoids modeled ghost motion. It overrides the selected move when that move fails the check and an alternative passes. This retains motion timing that the earlier filter missed; Appendix~\ref{sec:appendix-methods} gives the check's assumptions and limits.

With this guard, mean levels cleared rose from 5.00 to 12.40 for the early checkpoint and from 3.60 to 12.40 for the later checkpoint; both reached 16/25 full clears. Unlike the subsequent stall-recovery comparison, this H0-to-H1 comparison changed serving replicas from four to two. Batching can change numerical outputs even at temperature 0, so the saved-board replay gives cleaner evidence for the local repair than the full-game gain alone.

\section{How the Later Checkpoint Scored More Under a Fixed Harness}
\label{sec:score-behavior}
With either harness held fixed, the later checkpoint earned more points than the early checkpoint: on 24/25 paired seeds under the motion guard and 23/25 under the harness with stall recovery. The checkpoints had equal total clear counts within each harness. Figure~\ref{fig:behavior}b shows the score pairs under the repaired harness; only seeds 7 and 24 favor the early checkpoint. Under the repaired harness, the additional points came primarily from ghost captures.

\subsection{The Later Checkpoint Earns More Ghost Points}
Under the harness with stall recovery, mean ghost points rose from 22,800 for the early checkpoint to 53,304 for the later checkpoint. The additional 30,504 ghost points explain 83.5\% of the 36,512.4-point mean score gap. Captures per power pellet rose from 0.89 to 1.72, using total ghost captures divided by total power pellets consumed. Fruit adds 6,300 points to the gap; ordinary and power pellets contribute 291.6 fewer. Both checkpoints clear 23/25 games, while the later checkpoint scores 40.8\% higher.

Under the repaired harness, mean ghost points earned on moves logged under the interception strategy rose from 1,232 per game for the early checkpoint to 30,952 for the later checkpoint.

The capture advantage is already visible over levels 1--6, which both checkpoints completed on every seed. The later checkpoint earned more ghost points over those levels on all 25 paired seeds. Mean ghost points rose from 11,752 to 30,520. Mean total score over the same six levels rose from 46,102 to 66,130, a 43.4\% increase. This comparison fixes the completed level range; move counts within it can differ. The per-level traces and seed-paired calculation are included in the source bundle.

\subsection{The Direct Parent: The Last Training Stage}
To examine the last training stage, we compare the later checkpoint with its immediate parent, H399, under the repaired harness. The later checkpoint scores 32.9\% higher (125,954.8 versus 94,799.2), with higher scores on 22/25 seeds. All 25 seeds complete levels 1--6 at both checkpoints; over that range, mean score rises from 47,194 to 66,130, or 40.1\%.

The later checkpoint clears 23/25 games versus the parent's 22/25, but mean levels cleared fall from 12.84 to 12.60 (Table~\ref{tab:results}). The parent has two residual stalls with no spare life, so the harness cannot authorize an uncertain crossing. Appendix~\ref{sec:behavior} gives the remaining pellets and stall durations. The repair improved progress across the main checkpoint pair without eliminating every stall.

\subsection{The Original Model: Completion Versus Score}
\label{sec:base-comparison}
The original model (Base) shows why task completion must remain separate from score. Under the repaired harness, it clears all 25 games, compared with 23 for the later checkpoint. The later checkpoint nevertheless scores 30.3\% higher on average (125,954.8 versus 96,674.0) and higher on 23/25 paired seeds, including all 23 games that both clear.

\label{sec:power-window}
Seed 12 shows how the extra points accumulate. Both models clear the game. After an early power pellet, the original model continues collecting pellets and catches two ghosts for 200 and 400 points. The later checkpoint pursues ghosts under \textsc{Eliminate} and catches four in succession for 200, 400, 800, and 1,600 points. This seed has the median later-minus-original score gap, 31,200. The trajectories illustrate capture behavior, but the decision states and offered objectives were not verified identical. Appendix~\ref{sec:behavior} retains the exact moves and decision frequencies.

\section{What the Stall Teaches About Evaluation}
\label{sec:discussion}
\label{sec:stateful-audit}
The chamber loops exposed a mismatch between the behavior that needed repair and the short continuations used for profiling. A locally surviving agent could keep circling without collecting a pellet. Our historical profiler restored the simulator and RNG state but cleared harness progress history and the active route, then observed up to 20 moves. The repaired harness first checks for stalled progress after 64 moves and may permit an uncertain exit after 128. A fresh profile would end before either response could activate through continued stagnation. The historical profiles preceded this repair; this is a limit of applying that protocol to the new harness.

Retaining harness history changes what a replay can test. A saved game one move short of the 64-move trigger can exercise recovery on the next move if its progress counter is restored. Running longer from a fresh reset still cannot reproduce an earlier expenditure of the crossing allowance unless that state is retained. The active route and spent allowance, including expenditure before respawn, therefore belong with the saved board.

For this kind of repair, short survival tests should be paired with replays that retain harness history and run through the next pellet, level completion, game over, or a stated move limit. Recording life loss, recovery activation, and subsequent progress separately would test whether the harness achieves the intended recovery.

The two comparisons also suggest a next experiment: replace only the model's initial objective while holding the board, offered objectives, executor, and harness memory fixed. This would test whether the selected objective changes the outcome, complementing the observed checkpoint differences. Appendix~\ref{sec:stronger-claims} gives a prospective workflow for deciding between harness repair and further training. A prospective study could use failure traces to predict whether policy retraining or harness repair will help, then compare both interventions on held-out games.

\section{Related Work}
Arcade games support learning and planning research \citep{bellemare2013ale}; our adapted environment is not an Atari/ALE benchmark, and its scores are not directly comparable. Shielding enforces formal action constraints \citep{alshiekh2018shielding}, while Recovery RL learns a separate recovery policy \citep{thananjeyan2021recovery}. Our manually revised guard checks a short motion horizon and does not inherit those methods' guarantees.

DSPy optimizes language-model pipelines \citep{khattab2023dspy}, and GEPA optimizes prompts through reflection \citep{agrawal2026gepa}. Our comparisons track changes to executable control and model weights. Prioritized Level Replay targets learning potential \citep{jiang2021plr}; threat here estimates failure under a specified short-continuation contract.

\section{Conclusion}
At fixed checkpoints, repairing a harness that let Pac-Man circle without collecting pellets raised full clears from 16/25 to 23/25. At either fixed harness, the later checkpoint earned more points at the same total clear count; under the repaired harness, additional ghost points account for 83.5\% of the early-to-later score gap. The original model still cleared the most games. For the later checkpoint, choosing a harness by mean score alone would have favored the version that left more games unfinished.

Our findings motivate a process in which the model and harness evolve together. Policy updates can expose new execution faults, while harness repairs can create new opportunities for policy learning. A future master agent could coordinate this process using tools for trace analysis, counterfactual replay, harness modification, and RL training. Based on its diagnosis, it could revise execution rules or construct training states and launch a policy update, then evaluate the resulting model--harness pair. Each round would generate evidence for the next intervention. Comparing this process with approaches that improve only the policy or only the harness would test whether coordinating both mechanisms produces greater gains under matched budgets. Robotics offers a further setting for studying this interaction between learned decisions, motion planning, and recovery behavior.

\bibliography{references}
\appendix
\section{Reproducibility and Extended Methods}
\label{sec:appendix-methods}
\begin{table*}[t]
\centering
\begin{tabular}{llrr@{\hspace{1.2em}}rrrr}
\toprule
Checkpoint & Harness & $n$ & Mean cleared & Mean score & Full clears & Capped & Game overs \\
\midrule
E199 & H0 & 25 & 5.00 & 37,590.0 & 0 & 0 & 25 \\
HH199 & H0 & 25 & 3.60 & 44,813.6 & 1 & 0 & 24 \\
E199 & H1 & 25 & 12.40 & 88,448.4 & 16 & 7 & 2 \\
HH199 & H1 & 25 & 12.40 & 130,358.8 & 16 & 8 & 1 \\
E199 & H2 & 25 & 12.68 & 89,442.4 & 23 & 0 & 2 \\
HH199 & H2 & 25 & 12.60 & 125,954.8 & 23 & 0 & 2 \\
Base & H2 & 25 & 13.00 & 96,674.0 & 25 & 0 & 0 \\
H399 & H2 & 25 & 12.84 & 94,799.2 & 22 & 2 & 1 \\
\bottomrule
\end{tabular}

\caption{Full-game outcomes across eight configurations, each on seeds 0--24. A full clear completes all 13 playable levels; caps and game overs remain in the means. E199 and HH199 are the early and later checkpoints, H399 is the direct parent, and Base is the original model. All runs were complete at the November 15 evidence cut.}
\label{tab:results}
\end{table*}
\subsection{Frozen Artifacts and Implementation}
The source bundle contains 200 per-seed result records, anonymous source hashes, runtime contracts, and scripts that regenerate Table~\ref{tab:results} and Figure~\ref{fig:results}. The table and Appendix~\ref{sec:behavior} use the same November 15 evidence cut: all eight configurations and all 100 H2 traces are complete. H0, H1, and H2 denote the portal-progress baseline, motion-based action guard, and component-aware progress recovery. Their SHA-256 prefixes are \texttt{2df4bc6203fe}, \texttt{a2faf0f01609}, and \texttt{2de1019b17e2}; full hashes are in the data.

All configurations use the immutable ghost-map engine with snapshot schema version 3 and hash prefix \texttt{05e0ae62c34e}. The serving stack is PyTorch 2.11.0+cu129, SGLang 0.5.15.post1, and Transformers 5.12.1. Checkpoints share configuration and tokenizer assets, with 775 named tensors. Full-game evaluations use temperature 0, 25 concurrent games, a 10,000-move per-level cap, and no episode-wide cap. Reasoning mode is unchanged; game seeds do not fix inference scheduling. No model transport errors or policy fallbacks were recorded in the eight completed configurations.

Levels cleared counts fully completed levels; a full clear is 13. Map 0 is a title screen. Maximum level reached remains in the per-seed data and equals 13 for every configuration's maximum, so Table~\ref{tab:results} omits that constant column. Caps remain in both score and level aggregates.

The anonymized \path{data/portal-recovery-cases.json} records four pre-H0 snapshots from one HH199 game (seed 7, level 13), their empty candidate sets, initial positions, planned moves, and historical validation outcomes. Its source hashes link the compact record to the original audit and passing four-fixture test. These local replays are distinct from the 30 H2 snapshots from 15 games. The \path{data/crossed-comparison-audit.json} file joins full-game outcomes by seed and recomputes the E199--HH199 score and capture comparisons.

The motion guard is shared between the evaluation runner and RL adapter. It evaluates legal first directions using the ten-action motion check in Section~\ref{sec:motion-guard}. The check uses visible ghost velocity and conservative reachability after an unknown ghost replan, with dedicated handling for unsupported dynamics and special transitions. Failure to find a route is not proof of death: the search is bounded by its motion model and horizon. H2 passes 46 CPU regression tests in addition to the saved-state escape replays.

In the earlier HH199/H0 audit, emergency control issued the last move before each of 126 life losses. This identifies the final executing routine, not the cause of death. The earlier-state replays in Section~\ref{sec:motion-guard} test whether a different route was viable.

\begin{figure*}[t]
\centering
\includegraphics[width=\textwidth]{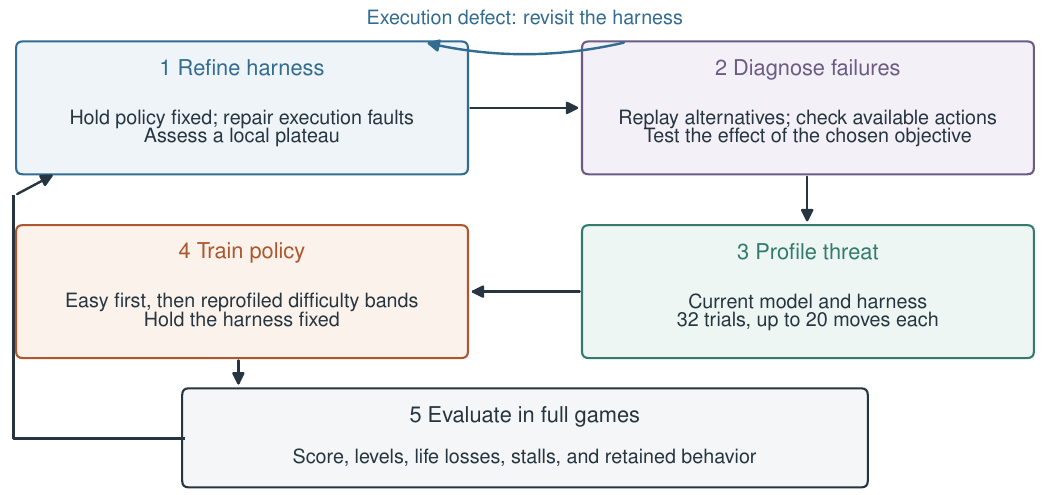}
\caption{Proposed workflow for a future study: diagnose failed execution, profile remaining difficulties, train the policy, and reassess full games with harness history retained. This diagram proposes how to choose an intervention; Figure~\ref{fig:lineage} records the training that actually occurred.}
\label{fig:workflow}
\end{figure*}

\subsection{Training History and Collection Details}
\label{sec:profile-details}
The selected lineage contains 200 easy-stage iterations to E199, 400 additional iterations on 551 reprofiled hard reference states to H399, and 200 additional iterations on 315 selected fresh hard states to HH199. The final stage completed its planned 600 iterations, through update 599; HH199 contains its first 200 updates and was retained for the harness comparisons described in Section~\ref{sec:methodology}. A separate medium branch used 200 iterations on 18 original-profile medium states. It is not an ancestor of H399 or HH199; its labels precede E199's reprofile, which found no medium states in the refreshed reference bank.

The 551-state selection preceded the later engine/harness repair series. Fresh H399 collection used a revised frozen configuration; H0/H1/H2 denote the later evaluation artifacts. The recorded history does not contain a measured harness-plateau gate before every RL stage. The original easy-first rationale was to limit premature specialization on a narrow hard-case distribution; no matched easy-first versus hard-first experiment tested that rationale.

The HH199 stage uses GRPO, a rollout batch of eight states, four sampled continuations per state, temperature 1, learning rate $10^{-6}$ with a constant schedule, and KL-loss coefficient 0.01 against the parent initialization. It uses Adam with weight decay 0.1 and binary continuation-survival reward without score or pellet shaping. Each stage uses its starting policy as the KL reference. Iterations count rollout updates, not primitive game moves. The hard stages initialize converted model weights with a reset optimizer. Stage budgets do not certify mastery. Appendix~\ref{sec:training-curves} shows the corresponding training reward curves.

For life-loss collection, retain earlier playable snapshots and sweep backward from the failure until estimated threat is at most $0.2$ or the available history is exhausted. This cutoff stops collection, not training, and does not certify a state as safe. The later H399 sweep stays within each life and also collects pellet-cleanup stalls. Its 25 games supply 107 life-loss windows and 155 cleanup-anchor entries. Cleanup anchors require at most ten remaining ordinary pellets and retain the first snapshots at 20 and 64 stagnant moves plus each segment's peak stagnation.

The sweep and anchors yield 1,451 unique measured H399 states: 1,190 hard (estimated threat greater than $0.6$), with 315 offering at least two initial candidate objectives, 92 one, and 783 none. Choice-aware filtering retained the 315 hard states with at least two initial candidate objectives for final-stage training; 263 have zero successful continuations in 32 attempts. The earlier E199 reprofile instead relabels the same 692 reference states: 141 below $0.2$ and 551 above $0.6$, with none in the easy or medium bands. Reprofiling the fixed bank measures difficulty at the same saved states; fresh collection changes the situations encountered as well. The banks contain correlated, adaptively selected states. Their changed composition and intervening repairs prevent a controlled before/after comparison of label distributions. Counts and contracts are retained in \texttt{data/threat-methodology.json}.

\subsection{Profiling Definitions and Uncertainty}
\label{sec:profile-formal}
A death identifies a failure, but the last state may already be too late to recover. Profiling earlier saved boards measures how often the current agent can continue successfully. Let $s$ be a saved simulator state and $A=(\pi,\mathcal H;E,\rho,\kappa)$ the policy, harness, engine, reset contract, and sampling settings. A continuation has $Y_L=1$ if it executes $L$ primitive moves without failure or completes the level alive earlier. Collision or life loss, exhaustion of invalid-objective retries, and inability to produce a move count as failure even if spare lives remain. We estimate threat from $N$ sampled continuations:
\begin{equation}
 \widehat T_A^L(s)=1-\frac{1}{N}\sum_{i=1}^{N}Y_L^{(i)},
 \qquad N=32,\quad L=20.
 \label{eq:threat-estimate}
\end{equation}
For example, 24 successful continuations out of 32 give estimated threat $0.25$. The target probability is
\begin{equation}
 T_A^L(s)=1-\Pr(Y_L=1\mid s,A).
 \label{eq:threat}
\end{equation}
This is the probability of failure under that continuation contract, not the probability of losing an entire game or an intrinsic property of the board.

Each attempt restores the simulator and RNG snapshot, clears harness progress history and the active route, and recomputes objectives. Profiling samples the model at temperature 1. The 32 attempts begin from the same saved state, rather than 32 game seeds. Infrastructure failures are retried separately and do not become game-failure labels.

Deduplicate saved states by hash and associate each estimate with its measured configuration. On bank $\mathcal B$, the empirical profile is $\widehat{\mathcal P}_A(\mathcal B)=\{(s,\widehat T_A^{20}(s)):s\in\mathcal B\}$. The selection bands are
\begin{equation}
 b(t)=\begin{cases}
 \text{below-easy},&0\leq t<0.2,\\
 \text{easy},&0.2\leq t<0.4,\\
 \text{medium},&0.4\leq t\leq0.6,\\
 \text{hard},&0.6<t\leq1,
 \end{cases}\quad t=\widehat T_A^{20}(s).
 \label{eq:threat-bands}
\end{equation}
For bank $\mathcal B_k$, configuration $A_k$, and interval $I$, selection is
\begin{equation}
 \mathcal D_k(I)=\{s\in\mathcal B_k:\widehat T_{A_k}^{20}(s)\in I\}.
 \label{eq:curriculum-selection}
\end{equation}
Choice-aware filtering additionally requires at least two candidate objectives at the initial decision. Applied to states with $\widehat T_A^{20}(s)>0.6$, it retained 315 states for final-stage training. Its purpose is to ensure an immediate policy choice; states with fewer initial objectives can still lead to later decisions. The measured completion and scoring changes come from the checkpoint--harness comparisons. These thresholds are experimental selection choices, not validated mastery boundaries.

Reprofiling the same saved states estimates a configuration-dependent change:
\begin{equation}
 \Delta\widehat T^L(s)=\widehat T_{A'}^L(s)-\widehat T_A^L(s),
 \qquad s\in\mathcal B.
 \label{eq:threat-refresh}
\end{equation}
A negative value means lower estimated local failure probability. Holding the engine, reset, and sampling contract fixed makes this comparison interpretable. Collecting fresh failures instead changes the visited state bank as well. No controlled training comparison establishes a benefit of refreshed labels over frozen labels here.

The wrappers allow up to three attempts on infrastructure errors and refuse to label a persistently failing rollout. Invalid objectives exhaust a separate three-attempt allowance and count as game failures, as do life loss and inability to produce a move. The H399 profile records Wilson intervals and separate death, invalid-action, no-move, pellet-progress, and level-clear outcomes. Under independent Bernoulli draws, the plug-in standard error satisfies
\begin{equation}
 \widehat{\mathrm{SE}}(\widehat T)
 =\sqrt{\frac{\widehat T(1-\widehat T)}{32}}
 \leq\frac{1}{2\sqrt{32}}\approx0.088.
 \label{eq:threat-uncertainty}
\end{equation}
Boundary assignments are noisy. Zero observed successes do not establish irrecoverability, and high threat does not ensure within-group reward variation for GRPO. The horizon, sample count, bands, and stopping threshold were not subjected to a sensitivity study. Historical labels predate H2 and require fresh measurements before describing recovery under that harness.

\subsection{Optional Workflow and Prospective Comparisons}
\label{sec:stronger-claims}
Figure~\ref{fig:workflow} proposes an alternating workflow motivated by the chamber stalls and capture behavior. Its intervention-selection rule has not been tested. Hold the policy fixed while repairing execution, profile residual failures, train with the harness fixed, and reassess both full-game behavior and harness execution.

In such a study, \emph{harness saturation} would mean a local empirical plateau within a declared repair class and budget, conditional on the policy and evaluation cases. The present history did not predeclare a plateau tolerance or search budget. Testing a switching rule would require those choices prospectively.

The immediate objective-choice test would hold simulator/RNG state, candidate sets, executor, and harness memory fixed while replacing the policy's objective. Repeat the comparison on held-out states and with independent training repetitions. A broader factorial study could compare both policies under both harnesses within predefined failure classes, reporting model and harness effects and their interaction:
\begin{align}
 I={}&[J(\pi_{\mathrm{child}},\mathcal H_{\mathrm{new}})
       -J(\pi_{\mathrm{parent}},\mathcal H_{\mathrm{new}})]\nonumber\\
    &-[J(\pi_{\mathrm{child}},\mathcal H_{\mathrm{old}})
       -J(\pi_{\mathrm{parent}},\mathcal H_{\mathrm{old}})].
\end{align}
Use a declared primary metric and uncertainty over evaluation and training seeds. Compare frozen versus refreshed labels on the same pool separately from new-failure collection, with matched budgets. Deterministic candidate selectors, Base under earlier harnesses, and recovery-component ablations would further separate model selection from executable control. Any efficiency claim would also require measuring human repair effort and compute.

\section{Trace-Based Behavioral Analysis}
\label{sec:behavior}
\begin{figure*}[t]
\centering
\includegraphics[width=\textwidth]{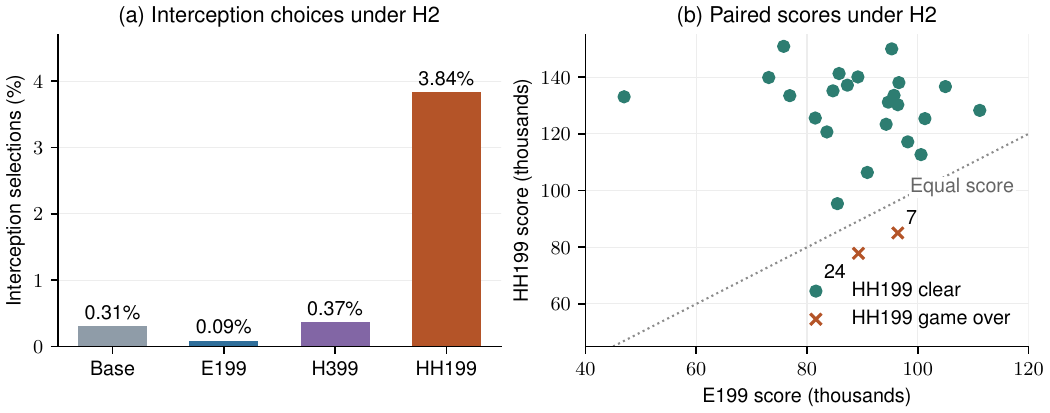}
\caption{Behavior under the harness with stall recovery. (a) The later checkpoint selects interception more often. Rates include choices later overridden; the logs do not show how often interception was offered. (b) The later checkpoint outscores the early checkpoint on 23/25 seeds. Labels mark the two exceptions, both later-checkpoint game overs; the dotted line marks equal scores.}
\label{fig:behavior}
\end{figure*}

\begin{table*}[t]
\centering
\begin{tabular}{lrrrrrr}
\toprule
Checkpoint & Ghost points & Fruit points & Ghosts / power pellet & Intercept choices & Moves & Life losses \\
\midrule
Base & 24,688 & 37,900 & 0.95 & 0.31\% & 8,066.5 & 2.80 \\
E199 & 22,800 & 33,100 & 0.89 & 0.09\% & 7,766.7 & 3.04 \\
H399 & 26,032 & 34,800 & 1.00 & 0.37\% & 8,973.3 & 3.08 \\
HH199 & 53,304 & 39,400 & 1.72 & 3.84\% & 9,119.0 & 3.32 \\
\bottomrule
\end{tabular}
\caption{Completed H2 evaluations, 25 games each. Points, moves, and life losses are per-game means. Capture efficiency and interception-choice share are ratios of pooled counts. Power-pellet counts include consumed pellets regardless of whether a ghost is captured.}
\label{tab:behavior}
\end{table*}

\textbf{Accounting and scope.} We reconstruct every score increment across 848,138 actions in 100 complete H2 episodes, 25 per checkpoint, from pellet removal, fruit-score timer resets, and ghost state/value transitions. Ordinary pellets give 10 points, power pellets 100, fruit 2,500, and ghost captures 200--1,600. Ghost rewards independently match capture-state and reward-value transitions. The fruit-score display timer persists across levels and is not a new reward. Aggregates include caps and game overs.

\textbf{Checkpoint behavior.} Base and E199 obtain 80.1\% and 83.0\% of ghost points during \textsc{Collect}. HH199 obtains 58.1\% during \textsc{Eliminate}, versus Base's 14.3\%; 800/1,600-point captures comprise 35.6\% of its captures, versus Base's 25.4\%. Motion-guard and component-recovery actions earn no ghost points directly, although they can enable later opportunities. Emergency, guard, and recovery actions comprise 29.9\%, 27.6\%, and 24.9\% for Base, E199, and HH199. Other actions execute new or continued plans through the same route planner.

\textbf{Base score decomposition.} Relative to Base, HH199 gains 28,616 mean ghost points, accounting for 97.7\% of the 29,280.8 total-score gap. It captures 91.24 ghosts per game versus 51.20 while consuming slightly fewer power pellets (53.12 versus 53.96): 1.72 versus 0.95 captures per pellet. Fruit adds 1,500 points and ordinary and power pellets contribute 835.2 fewer to the gap.

\textbf{Decision counts and capture timing.} Interception selections are 90/29,484 model decisions for Base, 26/29,195 for E199, 117/31,256 for H399, and 1,468/38,254 for HH199. Counts include overridden proposals. The logs omit complete offered objective sets, preventing offer-conditioned rates; these are choices along visited trajectories, not identical-state preferences. In seed 12, HH199 consumes a power pellet at move 45 and captures at 51, 60, 61, and 63 for 200, 400, 800, and 1,600 points during \textsc{Eliminate}. Base consumes its pellet at 47 and captures at 52 and 54 for 200 and 400 while continuing \textsc{Collect}. The trajectories record what each agent did; written reasons do not establish why an objective caused an outcome.

\textbf{Prefix and duration checks.} All checkpoints complete levels 1--6 on all 25 seeds. Mean scores over that range are 47,370 (Base), 46,102 (E199), 47,194 (H399), and 66,130 (HH199); mean ghost points are 12,952, 11,752, 13,872, and 30,520. The HH199--E199 ghost-point difference is positive on all 25 paired seeds. The source bundle records the per-seed sums in \path{data/six-level-ghost-comparison.json}. Across full games, relative to Base, HH199 earns 15.3\% more points per move while taking 13.0\% more moves; mean life losses rise from 2.80 to 3.32. HH199 spends 8.05\% of moves at least 64 moves past the last ordinary pellet, versus Base's 6.75\%. Higher score does not imply faster completion.

\begin{figure*}[t]
\centering
\includegraphics[width=0.955\textwidth]{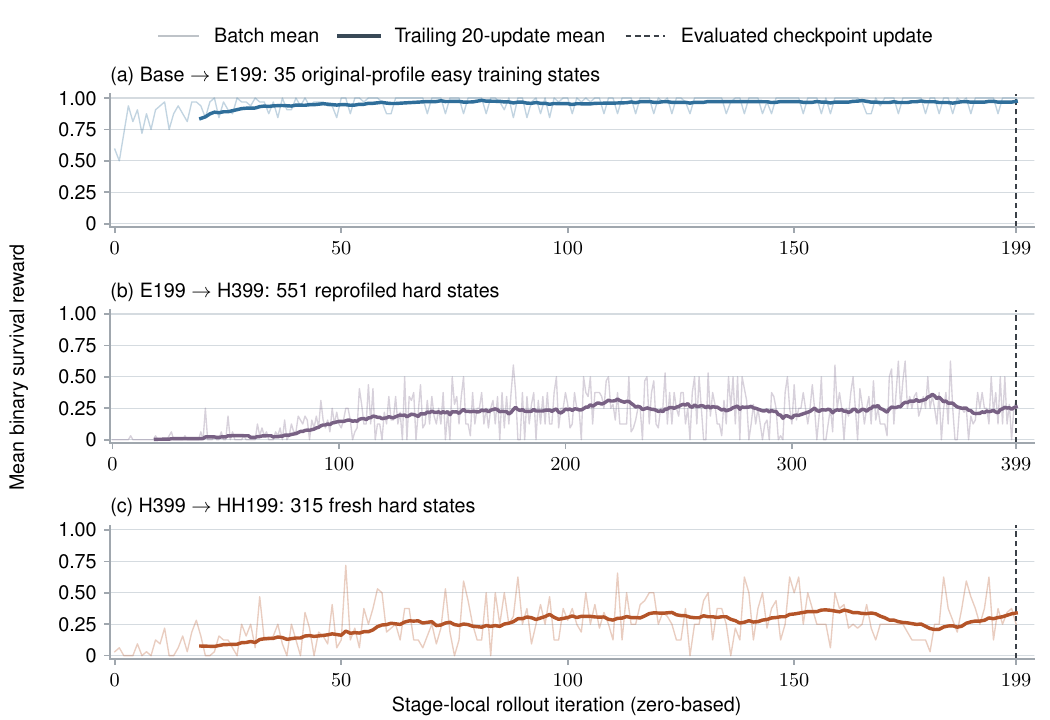}
\caption{Survival reward rises within each training segment ending at an evaluated checkpoint. Each point is the fraction of 32 sampled continuations that survived 20 moves or completed the level alive earlier. Faint lines show raw batch means; solid lines show a trailing 20-update mean, starting at update 19. Dashed lines mark the evaluated checkpoints: E199 and HH199 at update 199, H399 at 399. Panels share a reward scale and use stage-local update axes. Panel (c) ends at HH199; training continued through update 599. These curves describe sampled training continuations; they are not held-out evaluations.}
\label{fig:training-reward}
\end{figure*}

\textbf{Paired outcomes and regression timing.} The early and later checkpoints each cleared 23 seeds under H2, with 21 clears in common. The later checkpoint scores higher on every one of those 21 pairs. This is an outcome-conditioned descriptive check; the main comparison includes all 25 seeds. Mean levels cleared are 12.68 for the early checkpoint and 12.60 for the later checkpoint. The later checkpoint's seed-22 game over under H1 occurred on level 7 before its H2 full clear.

The two later-checkpoint regressions, seeds 7 and 24, contain 6,225 and 6,782 H2 moves, respectively. Maximum stagnation is 125 moves in seed 7 and 185 in seed 24; only seed 24 reaches 128, only on level 1. Neither records a recovery-issued move. Action attribution records the routine after any override, so it does not rule out indirect effects of the update. The first trajectory divergence remains unidentified.

\textbf{Parent control and residual stalls.} H399 has 22 full clears, one game over (seed 15), and two caps (seeds 1 and 6). HH199 has 23 clears, two game overs and no caps, but mean levels cleared fall from 12.84 to 12.60. H399's interception share is 0.37\% and captures per power pellet are 1.00, closer to Base than HH199. Seed 1 caps on level 13 with three pellets left and 9,211 stagnant moves; seed 6 caps with 26 pellets left and 9,117 stagnant moves. Both capped episodes end with zero spare lives and 128 emergency-owned final actions. Neither satisfies the uncertain-exit spare-life requirement. This identifies a boundary of the rule without establishing that no alternative escape exists.

\section{Training Reward Curves}
\label{sec:training-curves}
\textbf{Reward acquisition.} Each update samples four continuations from each of eight training states, using the binary continuation reward defined in Appendix~\ref{sec:profile-formal}. All three stages show increasing reward, with continuing batch-to-batch variation on the hard sets.
Within the segments ending at the evaluated checkpoints, mean reward over the first and last 20 updates increases from 0.838 to 0.973 for the stage producing E199; 0.003 to 0.261 for the stage producing H399; 0.077 to 0.339 for the stage producing HH199.

The curves measure survival-reward acquisition; Table~\ref{tab:results} and the traces separately assess full-game completion and scoring.

\textbf{Comparison scope.} State banks and policy references change between stages, and the hard stages reset the optimizer. Absolute reward levels therefore do not rank ability on a common test set. HH199 uses only the first 200 updates; the later 400 are excluded. The windows summarize training batches, not independent games or training repetitions.

\textbf{Data and reconstruction.} The bundle retains all 800 native W\&B batch means, source-history hashes, checkpoint cutoffs, and plotting code. Iteration indices are complete and unique; the source README documents extraction and smoothing.

\end{document}